\documentclass[letterpaper]{article} 
\usepackage{aaai2027}  
\usepackage[hyphens]{url}  
\usepackage{graphicx} 
\usepackage{natbib}  
\usepackage{caption} 
\usepackage{amsmath,amssymb,amsthm}
\usepackage{algorithm}
\usepackage{algorithmic}
\usepackage{booktabs}
\usepackage{multirow}
\usepackage{placeins}

\theoremstyle{plain}

\title{Who Gets the Better Model? Opportunity-Aware LLM Routing \\Under a Shared Premium Budget}
\author{
    Ting Zhou\textsuperscript{\rm 1},
    Hongtao Lv\textsuperscript{\rm 2,3}\thanks{Corresponding authors.},
    Lei Liu\textsuperscript{\rm 1}\footnotemark[1]
}
\affiliations{
    \textsuperscript{\rm 1}School of Software, Shandong University, Jinan, China\\
    \textsuperscript{\rm 2}Joint SDU-NTU Centre for Artificial Intelligence Research (C-FAIR), Shandong University, Jinan, China\\
    \textsuperscript{\rm 3}COSMOPlat Industrial Intelligence Research Institute (Qingdao) Co., Ltd., Qingdao, China\\
    ting.zhou@mail.sdu.edu.cn, lht@sdu.edu.cn, l.liu@sdu.edu.cn
}

\begin{document}
\maketitle
\begin{abstract}
Large language model (LLM) services often serve multiple users under a shared premium budget. This creates a distinct online routing problem: assigning a request to a premium model reduces the budget available to other users, while future requests and their potential upgrade gains remain unknown. Existing routers optimize quality--cost trade-offs at the request or workload level but do not explicitly coordinate premium access across users over time. To address this gap, we formulate a shared-premium-budget routing problem and introduce \textbf{PBShareRouter} (Premium-Budget Sharing Router), a lightweight online routing controller that applies primal--dual control to premium-model allocation. PBShareRouter defines a request's upgrade opportunity as the largest quality gain over the default across premium tiers and scores candidate models using predicted gains and charges. A global budget dual paces spending over elapsed time, while user-specific opportunity duals prioritize users with accumulated coverage deficits. Experiments on RouterBench and SPROUT with Oracle and learned action values show that PBShareRouter achieves the highest average response quality and lower-tail opportunity coverage across all six dataset--predictor settings when averaged across request volumes and multi-user workloads.
\end{abstract}

\section{Introduction}
\label{sec:intro}

Large language model (LLM) services increasingly support routine workloads across individuals, teams, and organizations, collectively generating high volumes of requests~\cite{chatterji2025people,wang2025framework,kemell2025still,zhao2024wildchat}. Default models are often available at no additional per-use cost under existing subscriptions, and teams may also deploy open-weight models locally for routine tasks~\cite{grattafiori2024llama,liu2024deepseek}. By contrast, access to more capable models is substantially more expensive and is commonly governed by a limited shared premium allowance over each billing period. For example, ChatGPT Enterprise and Edu users share a workspace-wide credit pool for advanced usage~\cite{openai2026flexiblepricing}, while GitHub Copilot Business and Enterprise users jointly consume pooled AI credits~\cite{github2026usagebilling}. As a result, premium access must be allocated selectively rather than uniformly across requests.

Determining which requests warrant premium access is nontrivial. Users often cannot tell whether a request would benefit from a stronger model or whether the default model is sufficient, and making this decision manually for every request is burdensome. LLM routing provides a promising approach by assigning each request to a model with an appropriate quality--cost profile~\cite{sakota2024fly,varangot2026doing}. Existing approaches include model cascades~\cite{chen2023frugalgpt,aggarwal2024automix,dekoninck2025unified}, preference-based selection~\cite{ong2024routellm}, and learned quality--cost estimation~\cite{somerstep2025carrot}. More recent work extends routing to workload-level constrained assignment~\cite{mei2025omnirouter} and online budget adaptation~\cite{zu2026barouter,panda2025adaptive}. These methods improve quality--cost efficiency but do not explicitly coordinate shared premium access across users over time.

\begin{figure}[t]
  \centering
  \includegraphics[width=0.98\columnwidth]{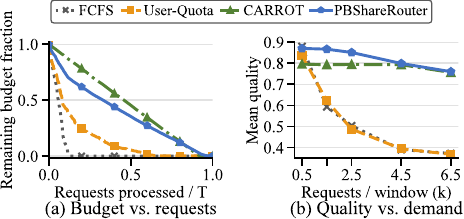}
  \caption{Comparison of routing policies on RouterBench with Oracle action values and a \$0.50 shared premium allowance. (a) Remaining allowance versus the fraction of requests processed under Full Mixed at $T=6{,}500$. (b) Mean response quality versus total request volume under Balanced.}
  \label{fig:fixed-window-motivation}
\end{figure}

When multiple users draw from the same allowance, premium usage by one user reduces what remains available to others. Differences in arrival time, request volume, and potential upgrade value can therefore lead to uneven access~\cite{sheng2024fairness,khan2024ensuring}. GitHub Copilot, for instance, notes that heavy usage by one licensed user may leave fewer pooled credits available to others~\cite{github2026budgetcontrols}. More generally, modest-value requests from an early high-volume user may consume much of the allowance before a later low-volume user encounters a request with substantially greater premium benefit. As illustrated in Figure~\ref{fig:fixed-window-motivation}, simple allocation rules do not resolve this tension: first-come-first-served (FCFS) access favors early or high-volume users, a fixed cost-sensitive policy (CARROT) cannot adapt to uneven demand over time, and equal per-user quotas (User-Quota) are too rigid to accommodate differences in users' demand and request value.

Under a shared premium allowance, the relevant value of a higher-tier model is not its absolute quality alone, but its improvement over the default for a given request. Each premium model therefore offers a default-relative upgrade gain, and the request's \emph{upgrade opportunity} is the largest such gain across premium tiers. This raises the central question: \emph{Who should receive access to higher-tier models within a fixed budget window when future user requests and their upgrade opportunities are unknown?}

To address this question, we introduce \textbf{PBShareRouter} (\underline{P}remium-\underline{B}udget \underline{Sharing} \underline{Router}), a lightweight routing controller that applies online primal--dual control to premium-model sharing across users. PBShareRouter is motivated by an offline allocation that maximizes total default-relative gain subject to a premium allowance and user-level opportunity-coverage targets. For each request, it combines predicted default-relative gains and premium costs with two dual signals: a global budget dual that paces spending over elapsed time and a user-specific opportunity dual that prioritizes users with accumulated coverage deficits. These duals are updated without knowledge of future arrivals or the final request count. Experiments on RouterBench and SPROUT with oracle and learned action values show improved average response quality and lower-tail opportunity coverage.

Our contributions are as follows:
\begin{enumerate}
\item We formulate shared-premium-budget routing for multi-user LLM services with unknown future requests.
\item We develop PBShareRouter, a lightweight online routing controller that combines elapsed-time budget pacing with opportunity-normalized user states to coordinate premium-model upgrades across users.
\item Experiments on RouterBench and SPROUT with oracle and learned action values demonstrate improved average response quality and lower-tail opportunity coverage.
\end{enumerate}

\section{Related Work}
\label{sec:related}

Early LLM routing methods primarily treat model selection as a per-query decision over a heterogeneous model pool. FrugalGPT~\cite{chen2023frugalgpt} reduces expensive model calls through cascades and early stopping, while Routing to the Expert~\cite{lu2024routing} and Hybrid LLM~\cite{ding2024hybrid} learn when different models are preferable for a given query. Other work improves router generalization or avoids direct router training, including benchmark-based routing for unseen tasks~\cite{shnitzer2023large} and ranking-based selection in Eagle~\cite{zhao2024eagle}. RouterBench~\cite{hu2024routerbench} further provides a response matrix and evaluation protocol for comparing routing policies.

Subsequent work develops richer signals for balancing model quality and cost. RouteLLM~\cite{ong2024routellm} learns from preference data, RouterDC~\cite{chen2024routerdc} learns query and model representations, and IRT-Router~\cite{song2025irt} models the relationship between query difficulty and model capability. Universal Model Routing~\cite{jitkrittum2025universal} and GraphRouter~\cite{feng2025graphrouter} further consider generalization to unseen candidate models. Cost-aware methods such as CARROT~\cite{somerstep2025carrot} jointly estimate model reward and cost, while IPR~\cite{feng2025ipr} adapts routing to user-specified quality--cost preferences and Causal LLM Routing~\cite{tsiourvas2026causal} learns policies from observational logs. These approaches mainly improve request-level model selection, without coordinating premium access across users sharing a common budget.

More recent work introduces explicit resource constraints across requests~\cite{yang2025quality}. OmniRouter~\cite{mei2025omnirouter} optimizes workload-level assignments under cost, performance, and capacity constraints, while robust batch-level routing~\cite{markovic2026robust} considers cost and capacity for concurrent queries. In online settings, Adaptive LLM Routing~\cite{panda2025adaptive} adapts model selection through feedback under budget constraints, training-free online routing~\cite{wu2026efficient} considers streaming decisions under resource limits, and BARouter~\cite{zu2026barouter} adjusts a budget penalty based on online consumption. These methods regulate aggregate resources but do not consider how premium access should be distributed across users with different upgrade opportunities. PBShareRouter targets shared-premium routing, where model choices are coupled by both aggregate allowance consumption and users' accumulated upgrade opportunities.

\begin{figure*}[t]
  \centering
  \includegraphics[width=0.90\textwidth]{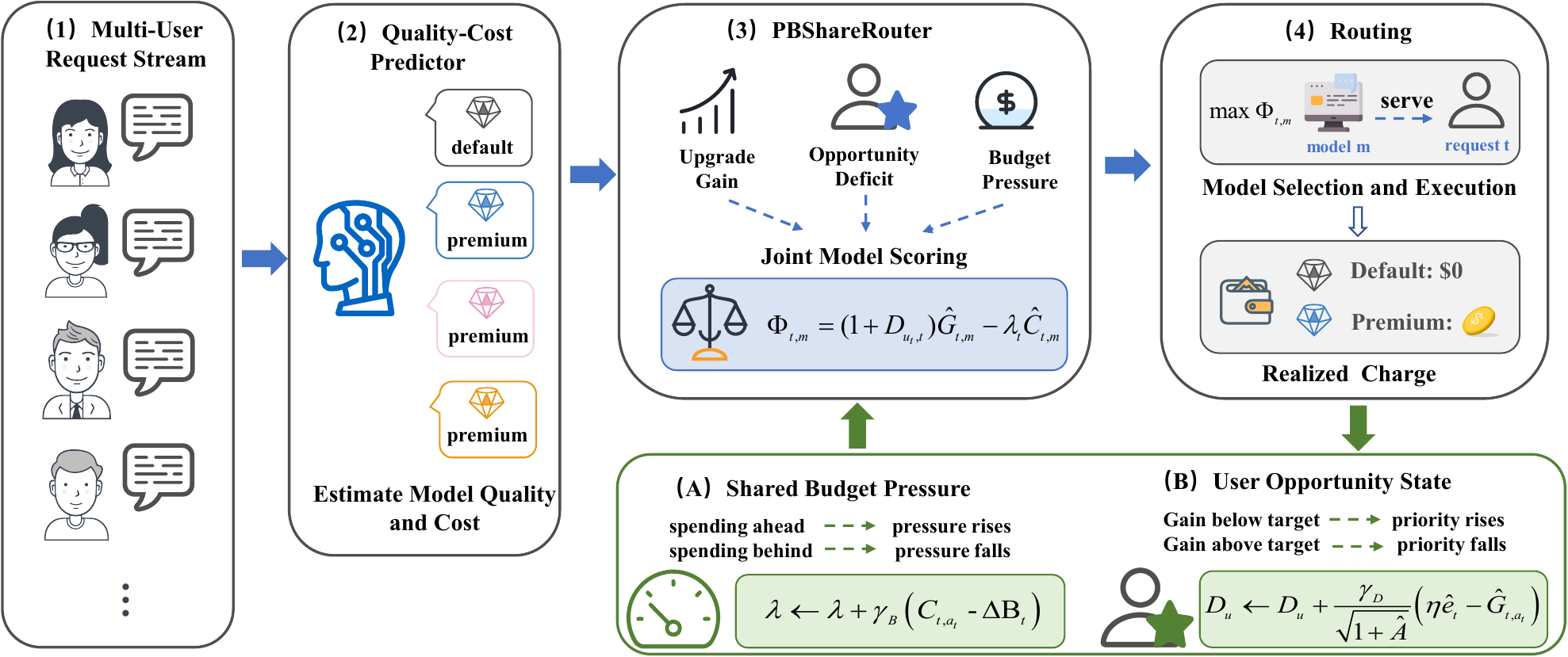}
  \caption{PBShareRouter framework. Predicted candidate-model quality and cost are converted into default-relative gains and premium charges, then combined with global budget and user opportunity duals for model selection. After execution, the realized charge updates budget pressure relative to the elapsed-time spending schedule, while the predicted opportunity residual updates the active user's opportunity state.}
  \label{fig:framework}
\end{figure*}

\section{Problem Formulation}
\label{sec:problem}

\paragraph{Online shared-allowance routing.}
Consider a budget window of duration $W$ with a shared premium allowance $B$. The model set is $\mathcal M=\{m_0,m_1,\ldots,m_K\}$, where $m_0$ is the default model and $m_1,\ldots,m_K$ are premium tiers. We use $m\in\mathcal M$ to denote a candidate model. At arrival $t$, the router observes request $r_t=(u_t,x_t,\theta_t)$, containing user $u_t$, prompt $x_t$, and arrival time $\theta_t\in[0,W]$, and selects a routing action $a_t\in\mathcal M$. For request $t$ and model $m$, let $q_{t,m}$ be a higher-is-better scalar quality and $c_{t,m}$ the full serving cost. Only premium tiers consume the allowance, so $C_{t,m_0}=0$ and $C_{t,m}=c_{t,m}$ for $m\neq m_0$. Charges are settled after completion and satisfy $C_{t,m}\le C_{\max}$. Because the default can already provide high-quality responses, allocating premium budget by absolute quality may favor upgrades with little added value. We therefore define default-relative gain as $g_{t,m}=[q_{t,m}-q_{t,m_0}]_+$, where $[z]_+=\max\{z,0\}$, giving $g_{t,m_0}=0$. Selecting $a_t$ yields quality $q_{t,a_t}$, charge $C_{t,a_t}$, and gain $g_{t,a_t}$. Let $T$ be the realized request count and $\mathcal U$ the users appearing in the window. Requests are processed sequentially. Future arrivals, $\mathcal U$, and $T$ are unknown.

\paragraph{Upgrade opportunity and coverage target.}
With multiple premium tiers, the \emph{upgrade opportunity} of request $t$ is the largest default-relative gain available from a premium model, $e_t=\max_{m\neq m_0}g_{t,m}$.
We use $\eta\in[0,1]$ as the target fraction of each user's total upgrade opportunity, requiring $\sum_{t:\,u_t=u}g_{t,a_t}\ge\eta\sum_{t:\,u_t=u}e_t$ for all $u\in\mathcal U$.

\paragraph{Offline allocation objective.}
Over a completed budget window, let $x_{t,m}\in\{0,1\}$ indicate whether request $t$ is assigned to model $m$, with $\sum_{m\in\mathcal M}x_{t,m}=1$. Given all requests, outcomes, and charges, the exact-budget offline reference maximizes total default-relative gain subject to the premium allowance and user-level coverage constraints:
\begin{equation}
\begin{aligned}
  \max_x\quad
  &\sum_{t=1}^T\sum_mx_{t,m}g_{t,m}\\
  \mathrm{s.t.}\quad
  &\sum_{t=1}^T\sum_mx_{t,m}C_{t,m}\le B,\\
  &\sum_{t:\,u_t=u}\sum_m x_{t,m}g_{t,m}
     \ge \eta\sum_{t:\,u_t=u}e_t,
     \quad \forall u\in\mathcal U,\\
  &\sum_mx_{t,m}=1,\qquad \forall t.
\end{aligned}
\label{eq:offline-constrained}
\end{equation}
Equation~\eqref{eq:offline-constrained} defines an exact-budget offline allocation for a specified coverage target. Its feasibility depends on the allowance and the realized distribution of upgrade opportunities. These constraints couple routing decisions through shared budget consumption and user-level opportunity coverage. In online routing, $\eta$ serves as a control target for user-dual updates, while realized coverage is determined by the available budget and arriving opportunities.

\section{PBShareRouter}
\label{sec:method}

Guided by this objective and constraint structure, PBShareRouter constructs a lightweight online controller for sequential routing. As illustrated in Figure~\ref{fig:framework}, its global budget state and user-specific opportunity states jointly determine when to spend the shared allowance and how to distribute upgrade value across users, without knowledge of future requests. We next describe the resulting routing score and online state updates.

\subsection{Primal--Dual Routing Score}

Online routing must decide without future arrivals or candidate-model outcomes, while each premium action affects the allowance and upgrade value available to later users. We therefore analyze the offline problem in Equation~\eqref{eq:offline-constrained} through a Lagrangian relaxation, which isolates a per-request action term from the budget and coverage constraints. This term motivates an online score with sequentially updated budget and user states.

Let $\lambda\ge0$ and $D_u\ge0$ denote the dual variables associated with the premium-allowance constraint and user $u$'s coverage constraint, respectively. The resulting Lagrangian is
\begin{multline}
  \mathcal L(x,\lambda,D)
  =\sum_{t,m}x_{t,m}g_{t,m}
  -\lambda\left(\sum_{t,m}x_{t,m}C_{t,m}-B\right)\\
  -\sum_{u\in\mathcal U}D_u\left(
  \eta\sum_{t:u_t=u}e_t
  -\sum_{t:u_t=u}\sum_mx_{t,m}g_{t,m}
  \right).
\label{eq:lagrangian-full}
\end{multline}
Collecting the dual terms by request yields
\begin{equation}
\begin{aligned}
  \mathcal L(x,\lambda,D)
  ={}&\lambda B-\eta\sum_tD_{u_t}e_t\\
  &+\sum_{t,m}x_{t,m}\left[
  (1+D_{u_t})g_{t,m}-\lambda C_{t,m}
  \right].
\end{aligned}
\label{eq:lagrangian-collected}
\end{equation}
Only the term $(1+D_{u_t})g_{t,m}-\lambda C_{t,m}$ in Equation~\eqref{eq:lagrangian-collected} depends on the selected model. The user dual increases the value of gain delivered to a user with unmet coverage, while the budget dual prices the premium charge. Given candidate outcomes, this term therefore provides a constraint-aware comparison among models.

Online decisions precede model execution, so candidate quality and realized charge are unavailable. Execution reveals only the selected model's outcome, leaving default-relative gains for candidate actions unobserved. Given a quality--cost predictor $f_\psi$, PBShareRouter estimates $(\widehat q_{t,m},\widehat c_{t,m})=f_\psi(x_t,m)$ and forms $\widehat G_{t,m}=[\widehat q_{t,m}-\widehat q_{t,m_0}]_+$. It sets $\widehat C_{t,m}=0$ for the default and $\widehat C_{t,m}=\widehat c_{t,m}$ for premium models. Substituting these estimates and the current dual states into the action-dependent term gives the online routing score
\begin{equation}
  \Phi_{t,m}
  =(1+D_{u_t,t})\widehat G_{t,m}
  -\lambda_t\widehat C_{t,m}.
\label{eq:lagrangian-score}
\end{equation}
Equation~\eqref{eq:lagrangian-score} combines predicted upgrade gain with the two dual signals. The user dual gives greater weight to valuable upgrades for users with larger deficits, while the budget dual makes premium actions more selective as spending pressure rises. Because the controller uses the predictor only through $\widehat G_{t,m}$ and $\widehat C_{t,m}$, it can operate with any quality--cost estimator that provides these quantities.

Let $R_t$ denote the settled balance before request $t$, with $R_1=B$. If $R_t>0$, PBShareRouter selects $a_t\in\arg\max_{m\in\mathcal M}\Phi_{t,m}$, with ties favoring $m_0$. Since the default score is zero, this choice decides whether and where to upgrade. Otherwise, $a_t=m_0$.

After execution, the realized charge $C_{t,a_t}$ updates the balance as $R_{t+1}=R_t-C_{t,a_t}$. Such postpaid accounting is common in usage-based LLM services, where output-dependent charges are finalized after generation. OpenAI provides a representative example: its API reports token usage with each response~\cite{openai2026tokenusage}, and its billing documentation notes that delayed cutoff after credit exhaustion can result in a negative balance~\cite{openai2026prepaidbilling}. Following this service model, PBShareRouter completes any premium response admitted while $R_t>0$. Under sequential admission, at most one premium call crosses the allowance, limiting overshoot to one premium charge.

\subsection{Online Dual Updates}

After each request, PBShareRouter updates its dual states using the realized charge and the predicted gain assigned to the selected action. The global update compares spending with an elapsed-time schedule, while the user update tracks the active user's opportunity deficit. See Algorithm~\ref{alg:pbshare-router}.

\begin{algorithm}[t]
\caption{PBShareRouter for One Budget Window}
\label{alg:pbshare-router}
\renewcommand{\algorithmicrequire}{\textbf{Inputs:}}
\renewcommand{\algorithmicensure}{\textbf{Outputs:}}
\begin{algorithmic}[1]
\REQUIRE $\mathcal M,m_0,f_\psi,B,W,\eta,\gamma_B,\gamma_D,\lambda_{\max},D_{\max}$
\ENSURE Routing actions $\{a_t\}$
\STATE $R\gets B$, $\lambda\gets0$, $\theta_{\mathrm{prev}}\gets0$
\FOR{each request $r_t=(u_t,x_t,\theta_t)$ in arrival order}
  \IF{$u_t$ appears for the first time}
    \STATE $D_{u_t}\gets0$, $\widehat A_{u_t}\gets0$
  \ENDIF
  \STATE $\Delta F_t\gets[(\theta_t-\theta_{\mathrm{prev}})/W]_+$
  \STATE $\Delta B_t\gets B\Delta F_t$, $\theta_{\mathrm{prev}}\gets\theta_t$
  \STATE $(\widehat q_{t,m},\widehat c_{t,m})\gets f_\psi(x_t,m)$ for all $m\in\mathcal M$
  \STATE Compute $\widehat G_{t,m}$ and $\widehat C_{t,m}$ from the predictor outputs
  \STATE $\widehat e_t\gets\max_{m\neq m_0}\widehat G_{t,m}$
  \STATE $\Phi_{t,m}\gets(1+D_{u_t})\widehat G_{t,m}-\lambda\widehat C_{t,m}$
  \IF{$R>0$}
    \STATE Select $a_t$ from the highest-scoring models in $\mathcal M$, choosing $m_0$ whenever it attains the maximum
  \ELSE
    \STATE $a_t\gets m_0$
  \ENDIF
  \STATE Execute $a_t$ and observe charge $C_{t,a_t}$
  \STATE $R\gets R-C_{t,a_t}$
  \STATE $\lambda\gets\Pi_{[0,\lambda_{\max}]}
  [\lambda+\gamma_B(C_{t,a_t}-\Delta B_t)]$
  \STATE $\widehat A_{u_t}\gets\widehat A_{u_t}+\widehat e_t$
  \STATE $D_{u_t}\gets\Pi_{[0,D_{\max}]}
  [D_{u_t}+\frac{\gamma_D}{\sqrt{1+\widehat A_{u_t}}}
  (\eta\widehat e_t-\widehat G_{t,a_t})]$
\ENDFOR
\end{algorithmic}
\end{algorithm}

To preserve premium capacity throughout the budget window, PBShareRouter sets a uniform elapsed-time spending schedule. Setting $\theta_0=0$, the schedule fraction between arrivals $t-1$ and $t$ is $\Delta F_t=[(\theta_t-\theta_{t-1})/W]_+$. The corresponding increment $\Delta B_t=B\Delta F_t$ specifies the target spending for this interval. Using elapsed time makes the schedule independent of $T$ and supports one controller across varying request volumes. The realized charge is then compared with $\Delta B_t$ to update the global budget dual:
\begin{equation}
  \lambda_{t+1}
  =\Pi_{[0,\lambda_{\max}]}
  \left[\lambda_t+\gamma_B
  \left(C_{t,a_t}-\Delta B_t\right)\right].
\label{eq:budget-dual-update}
\end{equation}
Here $\Pi$ denotes Euclidean projection, $\gamma_B$ is the step size, and $\lambda_{\max}$ caps the budget multiplier. A charge above the scheduled increment raises $\lambda_t$, increasing the cost pressure on subsequent premium actions. A charge below the increment lowers $\lambda_t$, allowing more budget to be used by later requests.

The global dual paces spending over time. In parallel, PBShareRouter maintains a state for each observed user to regulate how upgrade value is distributed. For request $t$, the predicted opportunity is $\widehat e_t=\max_{m\neq m_0}\widehat G_{t,m}$. Let $\widehat A_{u,t}$ denote the cumulative predicted opportunity observed for user $u$ before request $t$. When a user first appears, both $D_{u,t}$ and $\widehat A_{u,t}$ are initialized to zero. The active user's opportunity total then becomes $\widehat A_{u_t,t+1}=\widehat A_{u_t,t}+\widehat e_t$.

The coverage target defines a per-request residual $\eta\widehat e_t-\widehat G_{t,a_t}$, which compares the target share of predicted opportunity with the predicted gain allocated by the selected action. A constant step would allow high-volume users to accumulate greater dual pressure simply through more frequent updates. PBShareRouter therefore normalizes the update by cumulative predicted opportunity. The step is larger when little opportunity has been observed and decreases as opportunity accumulates, aligning the user state with opportunity deficit rather than request count. Accordingly, PBShareRouter uses the following update.
\begin{equation}
  D_{u_t,t+1}
  =\Pi_{[0,D_{\max}]}\!\left[
  D_{u_t,t}
  +\frac{\gamma_D\bigl(\eta\widehat e_t-\widehat G_{t,a_t}\bigr)}
  {\sqrt{1+\widehat A_{u_t,t+1}}}
  \right].
\label{eq:user-dual-update}
\end{equation}
Here $D_{\max}$ caps the user multiplier, and the states of other users remain unchanged. A positive residual increases the active user's dual and gives subsequent valuable upgrades greater weight. A negative residual decreases this priority.

Algorithm~\ref{alg:pbshare-router} summarizes the complete procedure. For each request, the predictor estimates candidate quality and cost, and PBShareRouter computes the predicted gains, upgrade opportunity, and elapsed-time spending target. It then scores the candidate models and executes the selected action. The realized premium charge settles the remaining budget and updates the global dual, while the opportunity residual updates the active user's dual before the next request arrives.

\subsection{Theoretical Analysis}

We bound budget overshoot and user-pressure accumulation and give a conditional aggregate-gain guarantee. Proofs are in Appendix~\ref{app:proofs}.

\paragraph{Budget overshoot.}
Sequential non-preemptive admission and $0\le C_{t,m}\le C_{\max}$ give $\sum_{t=1}^{T}C_{t,a_t}\le B+C_{\max}$.

\paragraph{User-pressure accumulation.}
Let $t_{u,1}<\cdots<t_{u,n}$ denote the first $n$ arrivals of user $u$, define $\widehat A_u^{(n)}=\sum_{j=1}^{n}\widehat e_{t_{u,j}}$, and let $D_u^{(j)}$ denote the user state immediately before its $j$th update, with $D_u^{(1)}=0$. Then
{\small
\[
\sum_{j=1}^{n}\![D_u^{(j+1)}-D_u^{(j)}]_+
\le2\gamma_D\eta\bigl(\sqrt{1+\widehat A_u^{(n)}}-1\bigr).
\]
}
The final state is also capped by $D_{\max}$. Thus, upward user pressure grows sublinearly with accumulated opportunity mass, reducing the tendency of frequent updates to disproportionately amplify high-volume users.

\paragraph{Conditional total-gain guarantee.}
Under exact gain/cost predictions, assume $B>0$,
Equation~\eqref{eq:offline-constrained} is feasible, and there exist constants
$0<r\le\bar r<\infty$ such that every positive-gain
candidate satisfies $C_{t,m}>0$ and
$r\le g_{t,m}/C_{t,m}\le\bar r$ in the routing
score's cost units. Let $G_{\mathrm{PB}}=\sum_t g_{t,a_t}$
and $\mathrm{OPT}$ denote Equation~\eqref{eq:offline-constrained}'s offline
optimal gain. The guarantee concerns aggregate gain
under sequential postpaid admission, while $\eta$
remains a user-coverage target. If $\lambda_{\max}<r$,
PBShareRouter guarantees, for arbitrary arrival orders,
\[
G_{\mathrm{PB}}\ge
\min\left\{\frac{r}{\bar r},
1-\frac{\lambda_{\max}}{r}\right\}\mathrm{OPT}.
\]

\section{Experiments}
\label{sec:exp}

\begin{table*}[t]
\centering
\small
\setlength{\tabcolsep}{3.0pt}
\begin{tabular}{@{}cclcccccc@{}}
\toprule
Dataset & Predictor & Metric & FCFS & User-Quota & BARouter & OmniRouter & CARROT & PBShareRouter\\
\midrule
 \multirow[c]{9}{*}{RouterBench}
 & \multirow[c]{3}{*}{Oracle} & Avg. Quality & .545 $\pm$ .003 & .536 $\pm$ .013 & .484 $\pm$ .005 & .587 $\pm$ .002 & .786 $\pm$ .001 & \textbf{.827 $\pm$ .003}\\
 &  & P10 & .366 $\pm$ .003 & .264 $\pm$ .008 & .223 $\pm$ .015 & .443 $\pm$ .016 & .734 $\pm$ .008 & \textbf{.848 $\pm$ .003}\\
 &  & Worst & .330 $\pm$ .008 & .104 $\pm$ .018 & .167 $\pm$ .026 & .358 $\pm$ .012 & .660 $\pm$ .016 & \textbf{.799 $\pm$ .012}\\
\cmidrule(lr){2-9}
 & \multirow[c]{3}{*}{RoBERTa} & Avg. Quality & .359 $\pm$ .005 & .366 $\pm$ .002 & .398 $\pm$ .002 & .581 $\pm$ .002 & .606 $\pm$ .001 & \textbf{.645 $\pm$ .003}\\
 &  & P10 & .043 $\pm$ .008 & .045 $\pm$ .006 & .102 $\pm$ .002 & .449 $\pm$ .012 & .467 $\pm$ .009 & \textbf{.540 $\pm$ .010}\\
 &  & Worst & .019 $\pm$ .008 & .019 $\pm$ .004 & .058 $\pm$ .007 & .353 $\pm$ .017 & .391 $\pm$ .020 & \textbf{.447 $\pm$ .032}\\
\cmidrule(lr){2-9}
 & \multirow[c]{3}{*}{KNN} & Avg. Quality & .356 $\pm$ .005 & .362 $\pm$ .002 & .381 $\pm$ .004 & .587 $\pm$ .001 & .609 $\pm$ .001 & \textbf{.653 $\pm$ .002}\\
 &  & P10 & .036 $\pm$ .005 & .044 $\pm$ .006 & .077 $\pm$ .005 & .480 $\pm$ .011 & .495 $\pm$ .015 & \textbf{.548 $\pm$ .024}\\
 &  & Worst & .014 $\pm$ .007 & .019 $\pm$ .004 & .038 $\pm$ .002 & .408 $\pm$ .016 & .404 $\pm$ .018 & \textbf{.449 $\pm$ .020}\\
\midrule
 \multirow[c]{9}{*}{SPROUT}
 & \multirow[c]{3}{*}{Oracle} & Avg. Quality & .792 $\pm$ .002 & .761 $\pm$ .006 & .732 $\pm$ .003 & .754 $\pm$ .003 & .887 $\pm$ .002 & \textbf{.903 $\pm$ .002}\\
 &  & P10 & .588 $\pm$ .004 & .443 $\pm$ .026 & .372 $\pm$ .008 & .506 $\pm$ .007 & .829 $\pm$ .010 & \textbf{.914 $\pm$ .006}\\
 &  & Worst & .547 $\pm$ .010 & .250 $\pm$ .027 & .284 $\pm$ .018 & .414 $\pm$ .022 & .766 $\pm$ .011 & \textbf{.876 $\pm$ .012}\\
\cmidrule(lr){2-9}
 & \multirow[c]{3}{*}{RoBERTa} & Avg. Quality & .612 $\pm$ .003 & .609 $\pm$ .003 & .641 $\pm$ .002 & .744 $\pm$ .001 & .760 $\pm$ .001 & \textbf{.784 $\pm$ .001}\\
 &  & P10 & .046 $\pm$ .005 & .055 $\pm$ .005 & .124 $\pm$ .026 & .475 $\pm$ .006 & .518 $\pm$ .014 & \textbf{.582 $\pm$ .009}\\
 &  & Worst & .012 $\pm$ .005 & .018 $\pm$ .007 & .058 $\pm$ .006 & .374 $\pm$ .018 & .405 $\pm$ .023 & \textbf{.474 $\pm$ .012}\\
\cmidrule(lr){2-9}
 & \multirow[c]{3}{*}{KNN} & Avg. Quality & .615 $\pm$ .002 & .612 $\pm$ .004 & .647 $\pm$ .002 & .755 $\pm$ .003 & .755 $\pm$ .003 & \textbf{.770 $\pm$ .000}\\
 &  & P10 & .057 $\pm$ .003 & .064 $\pm$ .003 & .145 $\pm$ .016 & .508 $\pm$ .006 & .517 $\pm$ .006 & \textbf{.531 $\pm$ .018}\\
 &  & Worst & .016 $\pm$ .002 & .023 $\pm$ .003 & .072 $\pm$ .007 & .416 $\pm$ .021 & .424 $\pm$ .020 & \textbf{.445 $\pm$ .010}\\
\bottomrule
\end{tabular}
\caption{Aggregate performance across five request volumes and four workloads. Entries are mean $\pm$ standard deviation over three seeds after averaging each seed across all loads and workloads.}
\label{tab:aggregate-performance}
\end{table*}

\subsection{Experimental Setup}

\paragraph{Benchmarks and protocol.}
We evaluate PBShareRouter using response-matrix replay.
RouterBench~\cite{hu2024routerbench} uses Mistral-7B as the default and WizardLM-13B, Yi-34B, and GPT-4 as premium tiers~\cite{jiang2023mistral,xu2024wizardlm,young2024yi,achiam2023gpt}. SPROUT~\cite{somerstep2025carrot} uses Granite-3-2B as the default and Llama-3.1-8B, GPT-4o-mini, and GPT-4o~\cite{hurst2024gpt} as premium tiers. Recorded dataset costs define premium charges, and the default has zero charge. We use Oracle action values and RoBERTa~\cite{liu2019roberta} and KNN predictors implemented following CARROT~\cite{somerstep2025carrot}. Oracle values isolate allocation behavior, while learned values evaluate end-to-end routing with estimated quality and cost. Predictors are frozen before testing. We fix $B=\$0.50$ on RouterBench and $B=\$0.80$ on SPROUT for $T\in\{500,1{,}500,2{,}500,4{,}500,6{,}500\}$. Each episode assigns task-stratified test requests sampled without replacement to 20 users. Results use seeds $\{0,1,2\}$ with matched requests, user assignments, and arrival orders across methods. PBShareRouter and CARROT select one configuration per dataset--predictor pair on validation and reuse it across all test settings. PBShareRouter and every baseline use the same postpaid admission and charge-settlement protocol. A premium call may begin while settled spending is below $B$, and its charge is settled after completion. Later requests use the default once the allowance is reached.

\paragraph{Workloads and metrics.}
Four controlled workloads vary user request volume, task mixture, and arrival pattern. Balanced uses equal volumes, a shared task mixture, and uniform arrivals. User-Heterogeneous combines Zipf volumes with user-specific mixtures. Burst-Heterogeneous combines Zipf volumes with a shared mixture and a middle-window burst. Full Mixed combines all three forms. We report three metrics: average response quality ($\overline q=T^{-1}\sum_{t=1}^{T}q_{t,a_t}$), P10, and Worst. For each user with positive cumulative opportunity, $\mathrm{OppRatio}_u=(\sum_{t:u_t=u}g_{t,a_t})/(\sum_{t:u_t=u}e_t)$ measures the delivered fraction of attainable default-relative improvement. Within each episode, P10 and Worst are the 10th percentile and minimum of this coverage across eligible users. Predictor training, workload construction, and configuration selection are detailed in Appendix~\ref{app:additional-results}.

\paragraph{Baselines.}
FCFS chooses the largest-gain premium action in arrival order while the shared ledger remains open. User-Quota divides the allowance equally and chooses the largest-gain premium action while the active user's share remains open. CARROT~\cite{somerstep2025carrot} selects its quality--cost coefficient following the original protocol. BARouter~\cite{zu2026barouter} uses its published cross-dataset setting and the realized request count required by its formulation. OmniRouter~\cite{mei2025omnirouter} fits one static policy at a validation load of 2,500 requests and transfers it to every test load. All methods use the same action values and charge accounting.
\begin{figure*}[!t]
  \centering
  \includegraphics[width=0.88\textwidth]{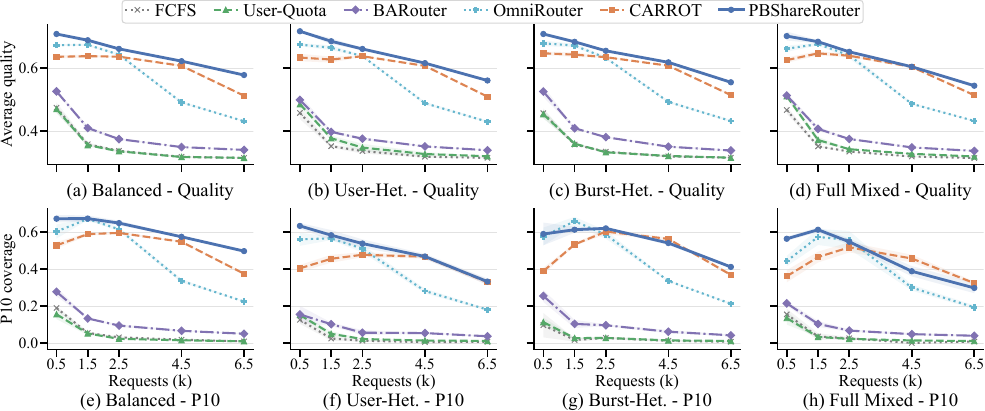}
  \caption{RouterBench performance across request volumes with frozen RoBERTa predictions and a fixed \$0.50 allowance. Columns show workloads and rows show average quality and P10. Bands denote one standard error over three matched seeds.}
  \label{fig:routerbench-roberta-workloads}
\end{figure*}

\subsection{Main Results}

\paragraph{Aggregate performance.}
Table~\ref{tab:aggregate-performance} reports the average performance across all request volumes and workloads. PBShareRouter achieves the highest average quality and P10 in all six dataset--predictor settings. Relative to the strongest baseline for each metric and setting, PBShareRouter improves average quality by $1.7$--$7.3\%$ and P10 by $2.8$--$15.6\%$, demonstrating improvements in both overall response quality and lower-tail opportunity coverage. Its advantage under Oracle values highlights the effectiveness of the allocation policy, while the gains with RoBERTa and KNN show that this advantage persists under prediction error.

\paragraph{Offline exact-budget references.}
Under the exact budget $B$, we re-evaluate PBShareRouter with its controller unchanged, admitting premium actions only when their realized charges fit the remaining allowance. Unlike deployment, this diagnostic uses realized charges before routing. The maximum difference in aggregate mean metrics between exact-budget and postpaid evaluation is approximately $0.167$ percentage points. We solve two fractional offline allocations using complete Oracle response matrices. Max-Gain maximizes total upgrade gain, with mean Oracle PBShareRouter quality within $1.66$ and $0.82$ percentage points of this reference on RouterBench and SPROUT, respectively. Max-Min maximizes minimum user opportunity coverage, supporting $\eta=0.8$ in 118 of 120 episodes ($98.3\%$), with optimal coverage $0.7763$ and $0.7898$ in the remaining two.

\begin{figure*}[!t]
  \centering
  \includegraphics[width=0.88\textwidth]{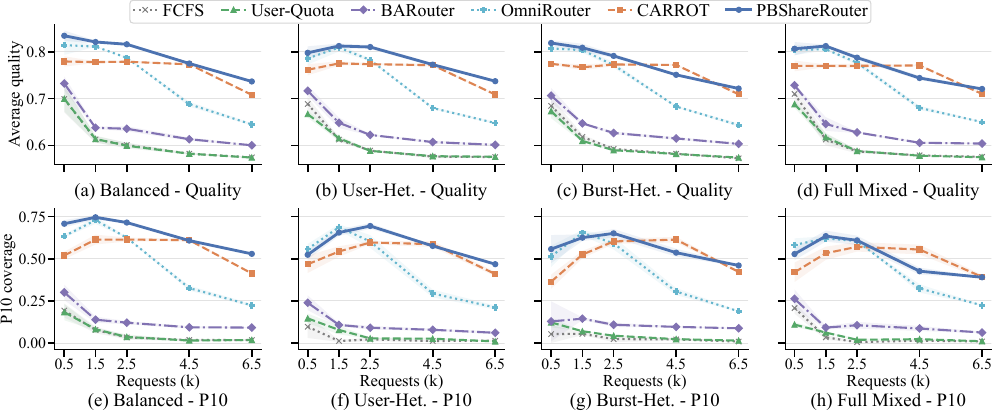}
  \caption{SPROUT performance across request volumes with frozen RoBERTa predictions and a fixed \$0.80 premium allowance. The layout and protocol match Figure~\ref{fig:routerbench-roberta-workloads}.}
  \label{fig:sprout-roberta-workloads}
\end{figure*}

\paragraph{Transfer across request volumes.}
Figures~\ref{fig:routerbench-roberta-workloads} and~\ref{fig:sprout-roberta-workloads} evaluate a fixed RoBERTa-based controller per dataset across request volumes. PBShareRouter outperforms CARROT in average quality in 20/20 RouterBench and 18/20 SPROUT settings, and in P10 in 17/20 and 15/20 settings, respectively. Notably, these gains extend to heterogeneous workloads with uneven user demand and arrival patterns. As request volume increases under a fixed allowance, both metrics generally decline, but PBShareRouter maintains a strong quality advantage across workloads. Its P10 gains are also evident across most settings, although the advantage narrows or occasionally reverses at the highest loads. These results demonstrate its ability to adapt to varying demand without knowing the final request count or retuning the controller for each load.

\begin{figure}[!t]
  \centering
  \includegraphics[width=\columnwidth]{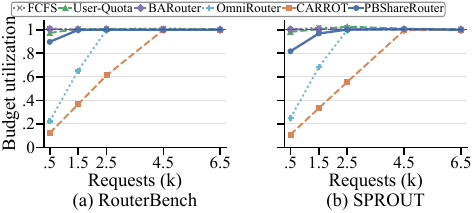}
  \caption{Postpaid budget utilization across request volumes with frozen RoBERTa values, averaged over four workloads and three seeds. The line marks the nominal allowance.}
  \label{fig:budget-utilization}

\par\vspace{\floatsep}
\begingroup
\captionsetup{type=table}
\centering
\small
\setlength{\tabcolsep}{2.2pt}
\begin{tabular}{@{}crrr@{\hspace{5pt}}rrr@{}}
\toprule
 & \multicolumn{3}{c}{Oracle} & \multicolumn{3}{c}{RoBERTa}\\
\cmidrule(lr){2-4}\cmidrule(l){5-7}
$T$ & $\Delta Q$ & $\Delta$P10 & $\Delta$Worst
 & $\Delta Q$ & $\Delta$P10 & $\Delta$Worst\\
\midrule
$0.5\mathrm{k}$ & $0.00$ & $-0.41$ & $+0.05$ & $-0.07$ & $+0.34$ & $+0.28$\\
$1.5\mathrm{k}$ & $+0.03$ & $+0.09$ & $+0.97$ & $+0.15$ & $+0.11$ & $+1.01$\\
$2.5\mathrm{k}$ & $-0.04$ & $+1.21$ & $+1.35$ & $+0.02$ & $+0.68$ & $+2.48$\\
$4.5\mathrm{k}$ & $-0.08$ & $+2.77$ & $+4.05$ & $-0.15$ & $+2.21$ & $+3.31$\\
$6.5\mathrm{k}$ & $-1.05$ & $+2.18$ & $+7.10$ & $-1.26$ & $+1.08$ & $+4.37$\\
\bottomrule
\end{tabular}
\caption{RouterBench user-dual ablation. Entries are Full-minus-No-dual differences in percentage points, averaged over four workloads and three matched seeds.}
\label{tab:no-user-dual-main}
\par
\endgroup

\end{figure}

\paragraph{Budget use across request volumes.}
Figure~\ref{fig:budget-utilization} compares budget utilization across request volumes. At $T=500$, FCFS, User-Quota, and BARouter nearly exhaust the allowance, whereas CARROT and OmniRouter leave much of it unused. PBShareRouter utilizes $89.7\%$ and $81.8\%$ of the allowance on RouterBench and SPROUT, respectively, increasing to $99.9\%$ and $96.9\%$ at $T=1{,}500$. Together with the quality and P10 results, these findings indicate that PBShareRouter adapts premium spending to varying demand.

\subsection{Ablation and Sensitivity Analysis}

\paragraph{Contribution of the user dual.}
Table~\ref{tab:no-user-dual-main} compares PBShareRouter with a variant that disables only the user-dual update. The two variants perform similarly under light demand, while the contribution of the user dual becomes more pronounced as budget scarcity increases. With both Oracle and RoBERTa values, the user dual improves lower-tail opportunity coverage at higher loads, with little impact on average quality except for a modest reduction at the highest load. These results highlight the role of the user dual in improving opportunity coverage under budget scarcity.

\begin{figure}[!t]
  \centering
  \includegraphics[width=0.98\columnwidth]{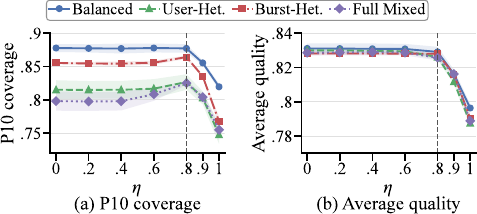}
  \caption{RouterBench--Oracle sensitivity to the coverage target across five request volumes. Bands show one standard error over three seeds.}
  \label{fig:eta-sensitivity}
\end{figure}

\paragraph{Effect of the coverage target.}
The coverage target $\eta$ guides user-dual updates, with $\eta=0.8$ used throughout the main experiments. Figure~\ref{fig:eta-sensitivity} examines its effect while holding other parameters and the allowance fixed. Targets up to $0.8$ yield stable or improved lower-tail coverage with little change in average quality, whereas larger values reduce both metrics. This suggests that an overly aggressive coverage target can be counterproductive under a limited premium budget.

\section{Conclusion and Discussion}
\label{sec:conclusion}

In this paper, we study allocating a shared premium allowance across users with unknown future requests and upgrade opportunities. PBShareRouter combines elapsed-time budget pacing with user-specific opportunity states in a lightweight online controller requiring neither future arrivals nor the final request count. On RouterBench and SPROUT, PBShareRouter achieves the highest aggregate quality and P10 coverage across request volumes and multi-user workloads with Oracle and learned values. These results show that PBShareRouter effectively coordinates budget pressure with user-level upgrade opportunities.

Our evaluation is limited to sequential response-matrix replay with immediate charge settlement. Future work will extend PBShareRouter to concurrent serving with budget reservation and asynchronous state updates, and evaluate its performance on real multi-user traces.

\bibliography{aaai2027}

\clearpage
\appendix
\counterwithin{figure}{section}
\counterwithin{table}{section}

\noindent\textbf{Supplementary Material.}
This supplementary material provides theoretical proofs
and additional experimental details supporting the main paper.
Appendix~A presents the proofs of the theoretical
results and a per-request score-robustness result.
Appendix~B details the experimental setup, extended
results, offline references, and additional ablations.

\section{Theoretical Analysis}
\label{app:proofs}

We prove the two controller properties and the conditional total-gain guarantee stated in the main paper, then give the per-request score-robustness result. The properties bound terminal overshoot under sequential postpaid admission and user-state growth under opportunity-normalized updates.

\paragraph{Budget overshoot.}
Under the sequential postpaid protocol, a premium call begins only while settled spending is below $B$. If no call crosses the allowance, total premium spending is at most $B$. Otherwise, let $t^\star$ be the call that first crosses it. Spending before $t^\star$ is below $B$, and the call adds at most $C_{\max}$. All later requests use the zero-charge default. Hence, total premium spending is at most $B+C_{\max}$.

\paragraph{User-pressure accumulation.}
Let $t_{u,1}<\cdots<t_{u,n}$ denote the first $n$ arrivals of user $u$.
Define $\Delta\widehat A_{u,j}=\widehat e_{t_{u,j}}$,
$\widehat A_u^{(0)}=0$, and
$\widehat A_u^{(j)}=\sum_{i=1}^{j}\widehat e_{t_{u,i}}$.
Index the user state so that $D_u^{(j)}$ is its value immediately before the
$j$th update and $D_u^{(j+1)}$ is its value afterward, with $D_u^{(1)}=0$.
For any $D\in[0,D_{\max}]$, projection satisfies
$[\Pi_{[0,D_{\max}]}(D+s)-D]_+\le[s]_+$. Applying this fact to the
user-dual update in Equation~\eqref{eq:user-dual-update} gives
\[
\begin{aligned}
  \relax[D_u^{(j+1)}-D_u^{(j)}]_+
  &\le
  \frac{\gamma_D}
  {\sqrt{1+\widehat A_u^{(j)}}}
  [\eta\widehat e_{t_{u,j}}
  -\widehat G_{t_{u,j},a_{t_{u,j}}}]_+\\
  &\le
  \frac{\gamma_D\eta\,\Delta\widehat A_{u,j}}
  {\sqrt{1+\widehat A_u^{(j)}}}.
\end{aligned}
\]
The second inequality uses $\eta\ge0$ and the nonnegativity of
$\widehat e_t$ and $\widehat G_{t,m}$. Because
$z\mapsto(1+z)^{-1/2}$ is decreasing and
$\widehat A_u^{(j)}=\widehat A_u^{(j-1)}+\Delta\widehat A_{u,j}$,
\[
  \sum_{j=1}^{n}
  \frac{\Delta\widehat A_{u,j}}
  {\sqrt{1+\widehat A_u^{(j)}}}
  \le
  \int_0^{\widehat A_u^{(n)}}\frac{dz}{\sqrt{1+z}}
  =
  2\bigl(\sqrt{1+\widehat A_u^{(n)}}-1\bigr).
\]
Summing over the positive updates proves the stated bound. Since $D_u^{(1)}=0$, the final multiplier cannot exceed their cumulative value. Combining this fact with $D_u^{(j)}\le D_{\max}$ gives
\[
  D_u^{(n+1)}\le
  \min\!\left\{D_{\max},
  2\gamma_D\eta\bigl(\sqrt{1+\widehat A_u^{(n)}}-1\bigr)\right\}.
\]

\paragraph{Proof of the conditional total-gain guarantee.}
Let $G_{\mathrm{PB}}=\sum_t g_{t,a_t}$ and $S=\sum_t C_{t,a_t}$. Under exact predictions, while the remaining balance is positive, dividing the routing score by $1+D_{u_t,t}>0$ makes selection equivalent to maximizing
\[
 g_{t,m}-\tau_t C_{t,m},\qquad
 \tau_t=\frac{\lambda_t}{1+D_{u_t,t}}\in[0,\lambda_{\max}].
\]
For $e_t=\max_m g_{t,m}>0$, choose $m_t^\star$ attaining $e_t$. Score maximization, nonnegative costs, and $C_{t,m_t^\star}\le e_t/r$ imply
\[
\begin{aligned}
 g_{t,a_t}
 &\ge g_{t,a_t}-\tau_t C_{t,a_t}\\
 &\ge e_t-\tau_t C_{t,m_t^\star}\\
 &\ge (1-\lambda_{\max}/r)e_t.
\end{aligned}
\]
The same bound holds trivially when $e_t=0$. Every selected premium action has positive gain: zero-gain actions have nonpositive scores, and ties favor the zero-score default.

If $S<B$, nonnegative charges ensure that the balance remains positive before every request. Summing the preceding inequality and using $\mathrm{OPT}\le\sum_t e_t$ yields
\[
 G_{\mathrm{PB}}\ge(1-\lambda_{\max}/r)\mathrm{OPT}.
\]
If $S\ge B$, every paid action has gain at least $r$ times its cost, so $G_{\mathrm{PB}}\ge rS\ge rB$. Every feasible offline solution spends at most $B$, and $g_{t,m}\le\bar r C_{t,m}$ also holds for zero-gain candidates. Consequently, $\mathrm{OPT}\le\bar r B$, giving
\[
 G_{\mathrm{PB}}\ge(r/\bar r)\mathrm{OPT}.
\]
Combining the two cases proves the claimed factor for arbitrary arrival orders. The budget overshoot bound above limits spending to $B+C_{\max}$. \hfill$\square$

\paragraph{Per-request score robustness.}
We characterize when prediction error leaves the routing decision unchanged. Fix the current dual states with a positive remaining balance and define the true-value score
$\Phi_{t,m}^{\star}=(1+D_{u_t,t})g_{t,m}-\lambda_t C_{t,m}$.
Suppose the predicted action values satisfy
$|\widehat G_{t,m}-g_{t,m}|\le\epsilon_G$ and
$|\widehat C_{t,m}-C_{t,m}|\le\epsilon_C$ for every candidate model.
Because $D_{u_t,t}\le D_{\max}$ and $\lambda_t\le\lambda_{\max}$,
the score in Equation~\eqref{eq:lagrangian-score} satisfies
\[
  |\Phi_{t,m}-\Phi_{t,m}^{\star}|
  \le (1+D_{\max})\epsilon_G+\lambda_{\max}\epsilon_C
  =:\delta .
\]
Let $m_t^{\star}$ be the unique maximizer of the true-value score. If
\[
  \Phi_{t,m_t^{\star}}^{\star}
  -\max_{m\ne m_t^{\star}}\Phi_{t,m}^{\star}>2\delta,
\]
then $m_t^{\star}$ also uniquely maximizes the predicted score.
Indeed, for every $m\ne m_t^{\star}$,
\[
  \Phi_{t,m_t^{\star}}
  \ge \Phi_{t,m_t^{\star}}^{\star}-\delta
  > \Phi_{t,m}^{\star}+\delta
  \ge \Phi_{t,m}.
\]
Thus, prediction perturbations preserve the routing decision whenever the
true score margin exceeds twice the induced score error.

\section{Supplementary Experiments}
\label{app:additional-results}

\subsection{Experimental Setup and Parameters}

\begin{figure}[t]
  \centering
  \includegraphics[width=0.86\columnwidth]{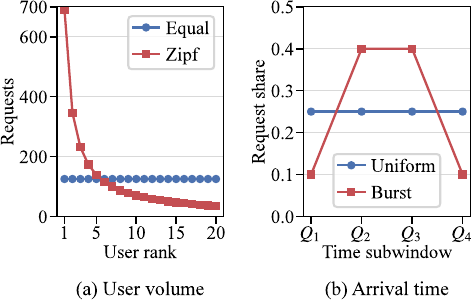}
  \caption{User-volume and arrival-time factors in the four workloads.}
  \label{fig:workload-volume-time}
\end{figure}

\paragraph{Workload generation.}
Figure~\ref{fig:workload-volume-time} summarizes variation in user demand and arrival time. User request volumes are either equal or follow Zipf weights $r^{-1}$, producing a small number of high-volume users and a larger number of low-volume users. User identities are randomized across seeds. Arrival times are normalized to $[0,1]$ and divided into four equal subwindows. Uniform and burst profiles allocate request shares $(.25,.25,.25,.25)$ and $(.10,.40,.40,.10)$ across these subwindows, respectively.

\begin{figure}[t]
  \centering
  \includegraphics[width=0.90\columnwidth]{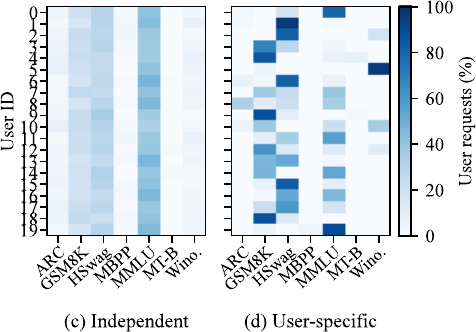}
  \caption{Representative RouterBench task-independent and user-specific assignments.}
  \label{fig:workload-task-patterns}
\end{figure}

\begin{figure}[t]
  \centering
  \includegraphics[width=0.90\columnwidth]{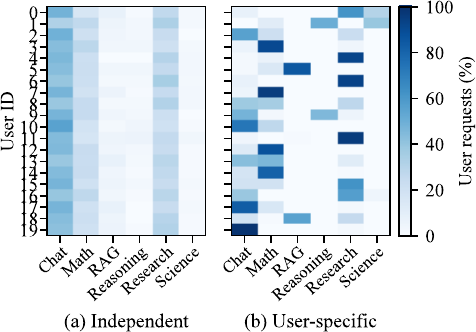}
  \caption{Representative SPROUT task-independent and user-specific assignments.}
  \label{fig:workload-task-patterns-sprout}
\end{figure}

Task composition is either shared, with every user following the overall task distribution $p^{\rm global}$, or user-specific, with $p_u\sim\operatorname{Dirichlet}(\alpha_{\rm task}p^{\rm global})$ and $\alpha_{\rm task}=1$. The latter produces distinct user preferences while preserving each user's request volume and the overall frequency of every task. Figures~\ref{fig:workload-task-patterns} and~\ref{fig:workload-task-patterns-sprout} illustrate the two assignment patterns. Balanced combines equal volumes, shared task composition, and uniform arrivals. User-Heterogeneous introduces Zipf volumes and user-specific task mixtures, Burst-Heterogeneous combines Zipf volumes with burst arrivals, and Full Mixed combines all three forms of heterogeneity.

\paragraph{Configuration selection.}
Validation uses task-stratified sampling with replacement. Gain denotes the mean per-request default-relative gain. For each dataset--predictor pair, we evaluate configurations jointly across validation request volumes, workloads, and seeds. We retain those within one standard error of the best Gain and P10, select the one with the highest Worst coverage, and break ties by Gain. Table~\ref{tab:v6-parameters} reports the resulting configurations. Every selected configuration uses $\lambda_{\max}=1$. CARROT selects $\mu$ by maximizing mean Gain over the same cross-load validation settings~\cite{somerstep2025carrot}. OmniRouter fits at 2,500 validation requests, BARouter uses its published configuration $U=1$ and $\eta_{\rm BA}=20$, and User-Quota assigns $B/20$ to each user. For numerical conditioning, scores and global updates use $\widetilde C=C/c_{\rm ref}$ and $\widetilde B=B/c_{\rm ref}$. This rescales the budget-dual coordinate without changing candidate rankings; admission and spending remain in dollars. The reference costs are $1.806\times10^{-4}$ for RouterBench and $3.510\times10^{-4}$ for SPROUT.

\paragraph{Predictor training.}
Following CARROT~\cite{somerstep2025carrot}, separate RoBERTa predictors estimate per-model quality and cost using the original 11-head RouterBench and 13-head SPROUT architectures, with losses masked to the routing roster. We first train the output heads for four epochs at $10^{-3}$ with the encoder frozen, then unfreeze the final two encoder layers for at most 12 epochs at $2\times10^{-5}$. RouterBench uses Huber losses for normalized quality and standardized per-model dollar cost. SPROUT uses binary cross-entropy with soft normalized-quality targets and Huber loss for log-transformed output-token counts. The RoBERTa predictors are optimized with AdamW using batch sizes of 32 for RouterBench and 16 for SPROUT, and the quality and cost checkpoints are selected separately by their respective validation losses. The training/validation splits contain 25,039/2,783 RouterBench and 30,968/6,636 SPROUT queries. At routing time on SPROUT, we combine the known input-token count, predicted output-token count, and benchmark model prices to obtain $\widehat C_{t,m}$; the ledger settles the realized dollar charge after execution. KNN performs cosine regression with uniform neighbor weighting over frozen all-MiniLM-L12-v2 embeddings. We select its number of neighbors on validation by minimizing the combined quality and cost RMSE, yielding $k=128$ on RouterBench and $k=32$ on SPROUT.

\begin{table}[t]
\centering
\footnotesize
\setlength{\tabcolsep}{4.0pt}
\begin{tabular}{@{}ccccc@{}}
\toprule
& & \multicolumn{2}{c}{PBShareRouter} & \multicolumn{1}{c}{CARROT}\\
\cmidrule(lr){3-4}\cmidrule(lr){5-5}
Dataset & Predictor & $\gamma_B$ & $\gamma_D$ & $\mu$\\
\midrule
\multirow{3}{*}{RouterBench}
 & Oracle & .0015 & 3 & .912\\
 & RoBERTa & .003 & 1 & .893\\
 & KNN & .001 & .1 & .869\\
\midrule
\multirow{3}{*}{SPROUT}
 & Oracle & .005 & 8 & .739\\
 & RoBERTa & .005 & .01 & .868\\
 & KNN & .005 & .1 & .661\\
\bottomrule
\end{tabular}
\caption{Validation-selected parameters for PBShareRouter and CARROT.}
\label{tab:v6-parameters}
\end{table}

\paragraph{Model tiers.}
\label{app:model-tiers}
For RouterBench~\cite{hu2024routerbench}, we evaluate all 120 choices of three premium tiers and require at least $90\%$ opportunity-envelope coverage, a $20\times$ cost range, and $10\%$ incremental opportunity from each tier. The selected tiers cover $94.3\%$ of the envelope across a $44.3\times$ mean-cost range, with the low, middle, and frontier tiers contributing $37.0\%$, $45.0\%$, and $18.0\%$ of opportunity mass. SPROUT~\cite{somerstep2025carrot} uses its benchmark tiers, which contribute $55.9\%$, $32.6\%$, and $11.5\%$ across a $20.2\times$ mean-cost range. For scale, the fixed allowances correspond to approximately 269 RouterBench and 182 SPROUT frontier-model calls at the median per-request cost, fewer than the 500 requests in our smallest workload.

\paragraph{Computing environment.}
Experiments ran on Ubuntu 22.04.5 with eight 24\,GB NVIDIA GeForce RTX 4090 GPUs, two Intel Xeon Silver 4214 CPUs, and approximately 1\,TB of system memory. We used Python 3.10.20, PyTorch 2.11.0 with CUDA 12.8, and Transformers 5.13.1.

\FloatBarrier

\subsection{Extended Main Results}

\begin{figure*}[p]
  \centering
  \includegraphics[width=0.58\textwidth]{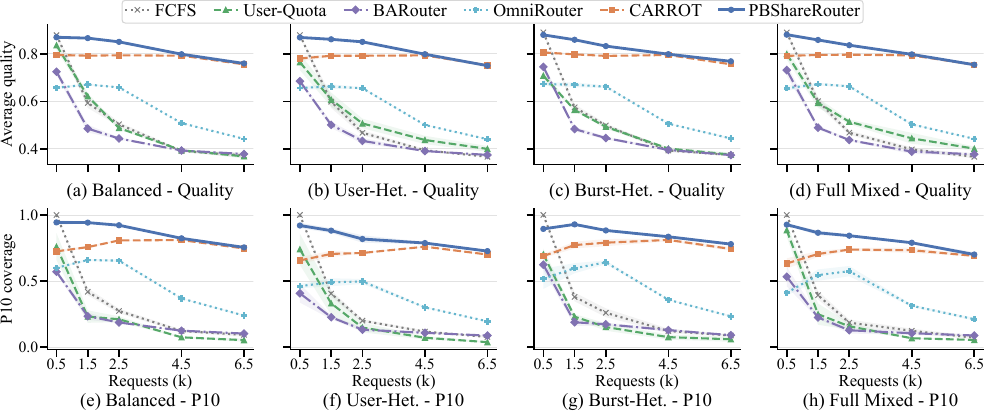}
  \caption{RouterBench Quality (top) and P10 (bottom) across request volumes with Oracle action values and a fixed \$0.50 allowance. Columns denote workloads; curves and bands show mean $\pm$ one standard error over three seeds.}
  \label{fig:app-rb-oracle}
\end{figure*}

\begin{figure*}[p]
  \centering
  \includegraphics[width=0.58\textwidth]{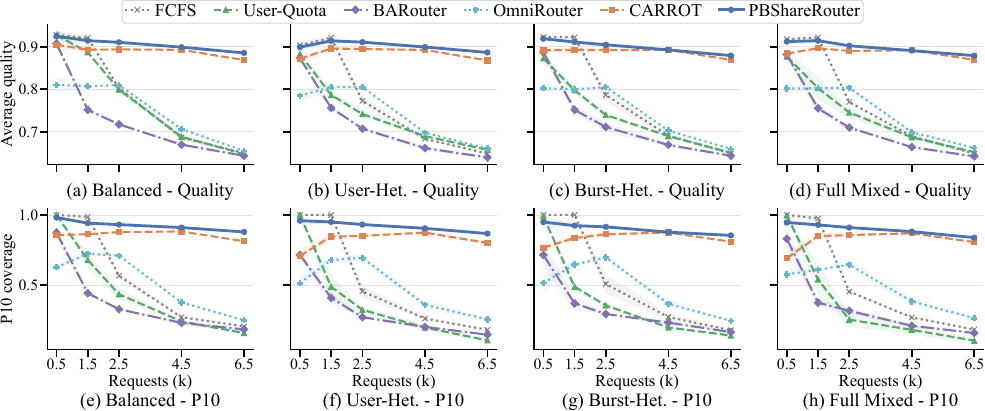}
  \caption{SPROUT Oracle results under a fixed \$0.80 allowance; the layout and aggregation follow Figure~\ref{fig:app-rb-oracle}.}
  \label{fig:app-sprout-oracle}
\end{figure*}

\paragraph{Oracle results across request volumes.}
To isolate allocation behavior from prediction error, Figures~\ref{fig:app-rb-oracle} and~\ref{fig:app-sprout-oracle} compare workload-specific Oracle results across request volumes. As volume grows under the fixed allowance, FCFS, User-Quota, and BARouter lose Quality and P10 rapidly, while OmniRouter declines more gradually. CARROT and PBShareRouter remain substantially more stable, with PBShareRouter leading P10 and generally matching or exceeding CARROT in Quality. Its P10 advantage is most pronounced in user-heterogeneous workloads, where uneven upgrade opportunities make user-level allocation more consequential. Curves show means and bands show one standard error over three seeds.

\begin{figure*}[p]
  \centering
  \includegraphics[width=0.58\textwidth]{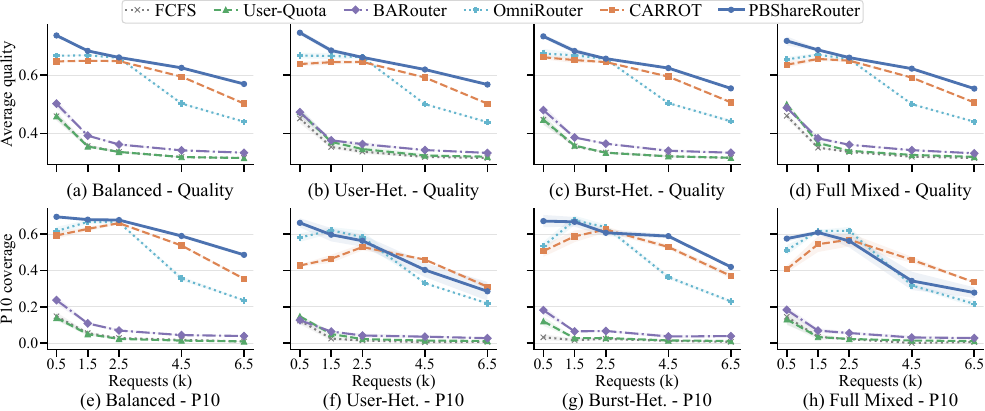}
  \caption{RouterBench Quality (top) and P10 (bottom) across request volumes with KNN action values and a fixed \$0.50 allowance. Columns denote workloads; curves and bands show mean $\pm$ one standard error over three seeds.}
  \label{fig:app-rb-knn}
\end{figure*}

\begin{figure*}[p]
  \centering
  \includegraphics[width=0.58\textwidth]{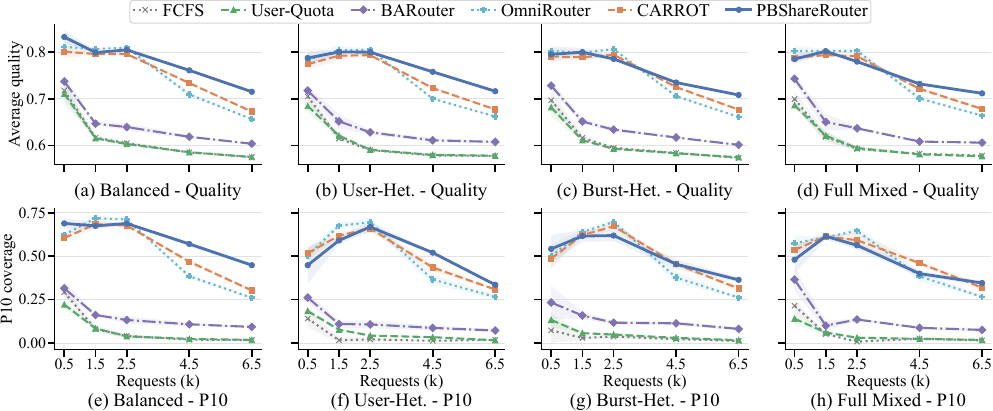}
  \caption{SPROUT KNN results under a fixed \$0.80 allowance; the layout and aggregation follow Figure~\ref{fig:app-rb-knn}.}
  \label{fig:app-sprout-knn}
\end{figure*}

\paragraph{KNN results across request volumes.}
To assess whether the main trends extend to a second learned estimator, Figures~\ref{fig:app-rb-knn} and~\ref{fig:app-sprout-knn} repeat the comparison with KNN action values. PBShareRouter retains clear Quality gains, but its P10 advantage is less uniform: CARROT or OmniRouter matches or exceeds it in several heterogeneous RouterBench settings, and the SPROUT curves overlap and change order across request volumes. This suggests that KNN captures broad quality--cost differences but smooths the finer default-relative gain distinctions needed for user-level allocation, making Quality gains clearer than lower-tail gains.

\paragraph{Budget accounting and exact-budget sensitivity.}
\label{app:strict-budget}
To test whether postpaid terminal crossing affects the comparison, we quantify its magnitude and repeat the evaluation under exact-budget admission. Table~\ref{tab:postpaid-overshoot} shows mean PBShareRouter excesses of \$0.00035 on RouterBench and \$0.00117 on SPROUT, including episodes without a crossing; every crossing remains within one premium charge. With the same exact-cost rule applied to all methods without retuning, Table~\ref{tab:strict-budget-differences} shows that PBShareRouter retains positive aggregate mean Quality, P10, and Worst differences against CARROT, OmniRouter, and BARouter. The maximum difference in aggregate mean metrics is approximately $0.167$ percentage points.

\begin{table}[t]
\centering
\footnotesize
\setlength{\tabcolsep}{1.8pt}
\begin{tabular}{llrrr}
\toprule
Dataset & Method & Over $B$ &
\shortstack{Mean excess\\(\$)} & \shortstack{Max excess\\(\% of $B$)}\\
\midrule
RouterBench & FCFS & 93.3\% & $3.90{\times}10^{-3}$ & 5.19\%\\
 & User-Quota & 77.2\% & $2.10{\times}10^{-3}$ & 3.65\%\\
 & BARouter & 100.0\% & $1.94{\times}10^{-3}$ & 5.48\%\\
 & OmniRouter & 60.0\% & $1.16{\times}10^{-4}$ & 0.27\%\\
 & CARROT & 32.8\% & $3.70{\times}10^{-5}$ & 0.13\%\\
 & PBShareRouter & 66.1\% & $3.52{\times}10^{-4}$ & 3.90\%\\
\midrule
SPROUT & FCFS & 87.8\% & $5.64{\times}10^{-3}$ & 9.78\%\\
 & User-Quota & 76.1\% & $5.42{\times}10^{-3}$ & 9.50\%\\
 & BARouter & 100.0\% & $2.98{\times}10^{-3}$ & 7.87\%\\
 & OmniRouter & 47.2\% & $1.81{\times}10^{-4}$ & 0.38\%\\
 & CARROT & 31.1\% & $8.80{\times}10^{-5}$ & 0.18\%\\
 & PBShareRouter & 41.7\% & $1.17{\times}10^{-3}$ & 9.08\%\\
\bottomrule
\end{tabular}
\caption{Terminal crossing under common postpaid settlement. We report the crossing rate, mean excess over all episodes, and maximum excess relative to $B$.}
\label{tab:postpaid-overshoot}
\end{table}

\paragraph{Offline exact-budget references.}
\label{app:offline-reference}
To assess quality headroom and the attainability of $\eta=.8$ under the exact budget, we solve fractional full-information Oracle references. Max-Gain upper-bounds quality, while Max-Min maximizes common user coverage. Table~\ref{tab:offline-reference-main} places strict-budget PBShareRouter within $1.66$ quality points of Max-Gain on RouterBench and $.82$ point on SPROUT, and shows that fractional Max-Min supports $\eta=.8$ in 118 of 120 episodes. Table~\ref{tab:offline-feasibility-by-load} resolves coverage by request volume; the two exceptions occur on RouterBench at $T=6{,}500$, reaching $.7763$ and $.7898$.

\begin{table}[!t]
\centering
\small
\setlength{\tabcolsep}{4.0pt}
\begin{tabular}{crrrr}
\toprule
& \multicolumn{1}{c}{Max-Gain} & \multicolumn{2}{c}{Max-Min} & \multicolumn{1}{c}{$\eta=.8$}\\
\cmidrule(lr){2-2}\cmidrule(lr){3-4}\cmidrule(l){5-5}
Dataset & $Q$ gap $\downarrow$ & Mean $\rho^\star$ & Min $\rho^\star$ & Supported\\
\midrule
RouterBench & $1.66$ & $.9145$ & $.7763$ & $58/60$\\
SPROUT      & $0.82$ & $.9675$ & $.9033$ & $60/60$\\
\bottomrule
\end{tabular}
\caption{Fractional exact-budget Oracle references. The quality gap, in percentage points, is Max-Gain minus strict-budget PBShareRouter. $\rho^\star$ is the largest common coverage from Max-Min; Supported counts episodes with $\rho^\star\geq.8$.}
\label{tab:offline-reference-main}
\end{table}

\begin{table}[!htbp]
\centering
\footnotesize
\setlength{\tabcolsep}{3.0pt}
\begin{tabular}{crrrr}
\toprule
& & \multicolumn{3}{c}{Maximum common coverage}\\
\cmidrule(lr){3-5}
Dataset & Requests & Episodes $\geq .8$ & Mean & Lowest\\
\midrule
RouterBench & 500 & 12/12 & 1.000 & 1.000\\
 & 1,500 & 12/12 & .963 & .941\\
 & 2,500 & 12/12 & .928 & .878\\
 & 4,500 & 12/12 & .864 & .825\\
 & 6,500 & 10/12 & .818 & .776\\
\midrule
SPROUT & 500 & 12/12 & 1.000 & 1.000\\
 & 1,500 & 12/12 & 1.000 & 1.000\\
 & 2,500 & 12/12 & .986 & .980\\
 & 4,500 & 12/12 & .943 & .939\\
 & 6,500 & 12/12 & .908 & .903\\
\bottomrule
\end{tabular}
\caption{Fractional support for $\eta=.8$ under exact budget $B$. Each row summarizes 12 episodes; Episodes $\geq.8$ counts those whose Max-Min optimum reaches the target.}
\label{tab:offline-feasibility-by-load}
\end{table}

\FloatBarrier

\begin{table}[!t]
\centering
\scriptsize
\setlength{\tabcolsep}{1.6pt}
\renewcommand{\arraystretch}{0.88}
\begin{tabular}{@{}llcrrr@{}}
\toprule
Dataset & Pred. & Baseline & $\Delta Q$ & $\Delta$P10 & $\Delta$Worst\\
\midrule
\multirow[c]{9}{*}{\rotatebox[origin=c]{90}{RouterBench}}
 & \multirow[c]{3}{*}{Oracle} & CARROT & $+4.15\!\pm\!.09$ & $+11.49\!\pm\!.36$ & $+14.11\!\pm\!1.01$\\
 & & OmniRouter & $+24.02\!\pm\!.07$ & $+40.57\!\pm\!.88$ & $+44.25\!\pm\!.82$\\
 & & BARouter & $+33.85\!\pm\!.21$ & $+61.73\!\pm\!1.06$ & $+61.87\!\pm\!1.73$\\
\cmidrule(lr){2-6}
 & \multirow[c]{3}{*}{RoBERTa} & CARROT & $+3.90\!\pm\!.25$ & $+7.28\!\pm\!.16$ & $+5.61\!\pm\!1.14$\\
 & & OmniRouter & $+6.44\!\pm\!.09$ & $+9.10\!\pm\!.13$ & $+9.30\!\pm\!1.23$\\
 & & BARouter & $+24.57\!\pm\!.16$ & $+43.70\!\pm\!.41$ & $+38.79\!\pm\!1.64$\\
\cmidrule(lr){2-6}
 & \multirow[c]{3}{*}{KNN} & CARROT & $+4.43\!\pm\!.15$ & $+5.26\!\pm\!.63$ & $+4.55\!\pm\!1.28$\\
 & & OmniRouter & $+6.58\!\pm\!.12$ & $+6.83\!\pm\!1.03$ & $+4.12\!\pm\!.50$\\
 & & BARouter & $+27.05\!\pm\!.20$ & $+47.12\!\pm\!1.10$ & $+41.09\!\pm\!1.20$\\
\midrule
\multirow[c]{9}{*}{\rotatebox[origin=c]{90}{SPROUT}}
 & \multirow[c]{3}{*}{Oracle} & CARROT & $+1.52\!\pm\!.02$ & $+8.45\!\pm\!.32$ & $+10.98\!\pm\!.68$\\
 & & OmniRouter & $+14.84\!\pm\!.13$ & $+40.79\!\pm\!.16$ & $+46.20\!\pm\!1.62$\\
 & & BARouter & $+16.86\!\pm\!.15$ & $+53.38\!\pm\!.06$ & $+58.86\!\pm\!1.82$\\
\cmidrule(lr){2-6}
 & \multirow[c]{3}{*}{RoBERTa} & CARROT & $+2.41\!\pm\!.03$ & $+6.35\!\pm\!1.02$ & $+6.88\!\pm\!1.46$\\
 & & OmniRouter & $+3.99\!\pm\!.03$ & $+10.74\!\pm\!.24$ & $+9.97\!\pm\!.90$\\
 & & BARouter & $+14.08\!\pm\!.13$ & $+45.30\!\pm\!.95$ & $+41.40\!\pm\!.34$\\
\cmidrule(lr){2-6}
 & \multirow[c]{3}{*}{KNN} & CARROT & $+1.53\!\pm\!.15$ & $+1.46\!\pm\!.75$ & $+2.32\!\pm\!1.82$\\
 & & OmniRouter & $+1.59\!\pm\!.14$ & $+2.36\!\pm\!.92$ & $+3.08\!\pm\!1.88$\\
 & & BARouter & $+12.26\!\pm\!.13$ & $+38.16\!\pm\!.46$ & $+37.33\!\pm\!.75$\\
\bottomrule
\end{tabular}
\caption{Strict-budget PBShareRouter-minus-baseline differences in percentage points, averaged over five request volumes and four workloads. Entries are mean $\pm$ one standard error over three matched seeds; positive values favor PBShareRouter.}
\label{tab:strict-budget-differences}
\end{table}

We also solve a fractional $\eta$-constrained Max-Gain reference, which maximizes total gain while requiring every eligible user to reach the target. All three references relax the binary assignments in Equation~\eqref{eq:offline-constrained} to $x_{t,m}\in[0,1]$ and therefore provide optimistic full-information comparisons. With Oracle action values, the quality gap reflects online-allocation headroom and the fractional relaxation, rather than prediction error.

We additionally solve integer Max-Gain and Max-Min through SciPy 1.15.2 with the HiGHS backend, presolve, a $10^{-6}$ relative MIP gap, and a 600-second limit. We retain positive-gain actions that are nondominated within each request using a $10^{-14}$ Pareto tolerance. Max-Min first maximizes common coverage $\rho$, then maximizes Gain subject to $\rho\ge\rho^\star-10^{-6}$. An $\eta=.8$ instance is integer-infeasible only when an optimal Max-Min solution has $\rho^\star+10^{-6}<.8$. Only optimal endpoints are treated as exact; time-limited solves remain unresolved.

Across 93 exactly solved episodes, fractional and integer Max-Gain quality differ by $0.0029$ percentage points on average and at most $0.0192$ percentage points. Common coverage differs by $0.208$ percentage points on average and at most $1.414$ percentage points. This close agreement on the solved episodes supports the fractional programs as informative upper references. The remaining 27 largest-volume instances reach the time limit and are treated as unresolved, so aggregate comparisons use the complete fractional results.

\subsection{Additional Ablations}
\label{app:multi-load-user-dual-ablation}

\paragraph{Controller component analysis.}
Tables~\ref{tab:learned-component-routerbench} and~\ref{tab:learned-component-sprout} compare User only ($\gamma_B=0$), Budget only ($\gamma_D=0$), and Full under frozen Oracle, RoBERTa, and KNN action values. All variants use the common postpaid ledger.

The ablation exposes complementary roles. The budget dual creates a scarcity-sensitive gain--charge boundary, while the user dual shifts this boundary toward users with larger opportunity deficits. With $\gamma_B=0$, every positive-gain premium action dominates the zero-score default, so User only has no boundary to alter; its unchanged behavior reflects this interaction rather than an irrelevant user state. With Oracle values, the user dual consistently improves lower-tail allocation over Budget only with little change in quality. Under learned values, its incremental effect varies with both the fidelity of predicted opportunity rankings and the validation-selected user-update strength. Less informative rankings reduce how precisely priority is directed, while a conservative $\gamma_D$ limits the magnitude of redistribution. Across predictors, the budget dual provides stable scarcity control, and the user dual adds the most when predicted opportunities support confident ranking.

\begin{table}[t]
\centering
\scriptsize
\setlength{\tabcolsep}{1.5pt}
\renewcommand{\arraystretch}{0.92}
\begin{tabular}{llrrrr}
\toprule
Values & Variant & Quality & P10 & Worst & Util.\\
\midrule
\multirow{3}{*}{Oracle}
 & User only & $54.50\!\pm\!.17$ & $36.64\!\pm\!.16$ & $33.03\!\pm\!.45$ & $94.16\!\pm\!.22$\\
 & Budget only & $82.94\!\pm\!.10$ & $83.66\!\pm\!.58$ & $77.23\!\pm\!.69$ & $85.40\!\pm\!.07$\\
 & Full & $82.72\!\pm\!.14$ & $84.83\!\pm\!.16$ & $79.94\!\pm\!.67$ & $85.47\!\pm\!.18$\\
\midrule
\multirow{3}{*}{RoBERTa}
 & User only & $35.85\!\pm\!.32$ & $4.26\!\pm\!.44$ & $1.89\!\pm\!.48$ & $100.81\!\pm\!.09$\\
 & Budget only & $64.79\!\pm\!.10$ & $53.12\!\pm\!1.01$ & $42.46\!\pm\!1.33$ & $97.90\!\pm\!.03$\\
 & Full & $64.53\!\pm\!.18$ & $54.00\!\pm\!.58$ & $44.75\!\pm\!1.83$ & $97.97\!\pm\!.04$\\
\midrule
\multirow{3}{*}{KNN}
 & User only & $35.58\!\pm\!.28$ & $3.59\!\pm\!.30$ & $1.38\!\pm\!.41$ & $100.82\!\pm\!.15$\\
 & Budget only & $65.46\!\pm\!.07$ & $55.39\!\pm\!1.44$ & $45.52\!\pm\!.81$ & $99.04\!\pm\!.14$\\
 & Full & $65.28\!\pm\!.10$ & $54.85\!\pm\!1.39$ & $44.93\!\pm\!1.16$ & $99.03\!\pm\!.13$\\
\bottomrule
\end{tabular}
\caption{RouterBench controller ablation. Entries are percentages reported as mean $\pm$ one standard error over three seeds after averaging five request volumes and four workloads.}
\label{tab:learned-component-routerbench}
\end{table}

\begin{table}[t]
\centering
\scriptsize
\setlength{\tabcolsep}{1.5pt}
\renewcommand{\arraystretch}{0.92}
\begin{tabular}{llrrrr}
\toprule
Values & Variant & Quality & P10 & Worst & Util.\\
\midrule
\multirow{3}{*}{Oracle}
 & User only & $79.20\!\pm\!.10$ & $58.76\!\pm\!.22$ & $54.66\!\pm\!.56$ & $86.22\!\pm\!.13$\\
 & Budget only & $90.26\!\pm\!.09$ & $90.92\!\pm\!.38$ & $86.10\!\pm\!.74$ & $72.96\!\pm\!.43$\\
 & Full & $90.26\!\pm\!.10$ & $91.39\!\pm\!.32$ & $87.63\!\pm\!.72$ & $73.23\!\pm\!.45$\\
\midrule
\multirow{3}{*}{RoBERTa}
 & User only & $61.15\!\pm\!.16$ & $4.59\!\pm\!.32$ & $1.19\!\pm\!.29$ & $100.95\!\pm\!.15$\\
 & Budget only & $78.36\!\pm\!.05$ & $58.22\!\pm\!.49$ & $47.46\!\pm\!.72$ & $95.90\!\pm\!.24$\\
 & Full & $78.37\!\pm\!.05$ & $58.18\!\pm\!.50$ & $47.43\!\pm\!.68$ & $95.91\!\pm\!.24$\\
\midrule
\multirow{3}{*}{KNN}
 & User only & $61.50\!\pm\!.13$ & $5.70\!\pm\!.16$ & $1.58\!\pm\!.13$ & $100.88\!\pm\!.22$\\
 & Budget only & $77.03\!\pm\!.02$ & $53.45\!\pm\!.94$ & $45.18\!\pm\!.71$ & $95.68\!\pm\!.09$\\
 & Full & $77.03\!\pm\!.02$ & $53.12\!\pm\!1.04$ & $44.54\!\pm\!.59$ & $95.71\!\pm\!.10$\\
\bottomrule
\end{tabular}
\caption{SPROUT controller ablation with the same aggregation and units as Table~\ref{tab:learned-component-routerbench}.}
\label{tab:learned-component-sprout}
\end{table}

\end{document}